\pdfoutput=1
\documentclass[
]{ceurart}

\usepackage{listings}
\usepackage{todonotes}
\usepackage{url}
\newcommand{\VillanovaBase}{\textsc{Villanova-2B-Base-2603}\xspace}
\newcommand{\VillanovaSFT}{\textsc{Villanova-2B-2603}\xspace}
\newcommand{\VillanovaVLM}{\textsc{Villanova-2B-VL-2603}\xspace}

\newcommand{\gr}{\cellcolor{rowgray}}

\begin{document}

\copyrightyear{2026}
\copyrightclause{Copyright for this paper by its authors.
  Use permitted under Creative Commons License Attribution 4.0
  International (CC BY 4.0).}

\conference{CLiC-it 2026: Twelfth Italian Conference on Computational Linguistics,
  September 14--16, 2026, Palermo, Italy}

\title{Villanova-2B: European Open Multilingual and Multimodal Language Models}

\author[1]{Stefano Simonazzi}[%
email=ssimonazzi@villanova.ai
]
\cormark[1]

\author[1,2]{Kamyar Zeinalipour}[%
email=k.zeinalipour@yukai.it,
]

\author[3]{Matteo Gabburo}[%
email=matteo.gabburo@aithlas.com
]

\author[1]{Daniela Baiamonte}[%
email=dbaiamonte@villanova.ai
]
\cormark[1]

\author[1]{Elena Fano}[%
email=efano@villanova.ai
]

\author[1]{Andrea Zugarini}[%
email=azugarini@villanova.ai
]
\cormark[1]

\address[1]{Villanova.ai, Cagliari, Italy}
\address[2]{Yukai!, Arezzo, Italy}
\address[3]{Aithlas, Vicenza, Italy}

\cortext[1]{Corresponding author.}

\begin{abstract}
The rapid progress of large language models has been concentrated in English-centric, often closed systems, leaving many European languages underserved and limiting the transparency, sovereignty, and reproducibility that open development affords. To help close this gap, we present \textsc{Villanova-2B}, a family of open language models focusing on five European languages (English, German, French, Italian, and Spanish), spanning text and vision-language understanding. We describe the full development pipeline: the pre-training of a 2.4-billion-parameter base model on 4.4 trillion tokens across three sequential phases; an instruct model obtained via Supervised Fine-Tuning on a curated multilingual mixture of 1.7M instruction-response pairs; and a Vision-Language model trained with a two-stage LLaVA-style recipe spanning general and document VQA, diagram understanding, captioning, and multilingual visual instruction following. A central concern across every stage is licensing compliance: we audit and, where necessary, regenerate training data to exclude content produced by proprietary models whose terms prohibit their use for pre-training, relying only on permissively licensed open-weight models, so that all released checkpoints are suitable for both research and commercial use. \VillanovaBase achieves the highest multilingual benchmark average among open models of comparable size, \VillanovaSFT leads all fully open models, and \VillanovaVLM constitutes the first European licensing-audited vision-language model at this size. We report the architectural choices, training strategies, and benchmark evaluations for each stage, and release all resulting checkpoints to support transparent reuse and adaptation by the community.
\end{abstract}


\maketitle

\section{Introduction}
The progress of large language models (LLMs) has been overwhelmingly concentrated in English-centric systems, a large fraction of which are closed: their weights, training data, and development recipes are withheld from public scrutiny. Even among models advertised as open there is a wide spectrum of openness. Many release weights alone, omitting the data composition, intermediate checkpoints, and training documentation that would allow others to reproduce, audit, or meaningfully build on the work.

A handful of efforts have pushed toward genuinely open development. \textsc{OLMo}~\cite{olmo2025olmo3} and \textsc{SmolLM}~\cite{allal2025smollm2smolgoesbig} release not only weights but also data, recipes, and evaluation pipelines, establishing strong references for fully reproducible English-centric models. For multilingual settings, the picture is sparser. \textsc{Salamandra}~\cite{gonzalez2025salamandra} and \textsc{EuroLLM}~\cite{martins2024eurollmmultilinguallanguagemodels} target European languages with open weights, and most recently \textsc{Apertus}~\cite{apertus2025apertus}, was released as a fully open, transparent, multilingual model with transparency, and regulatory compliance as explicit design principles. These projects mark important steps, yet open models that are simultaneously multilingual for European languages, fully documented, compliantly licensed for commercial use, and extended to multimodal understanding remain scarce.
This gap matters for Europe in particular. The continent's linguistic diversity is poorly served by English-oriented LLMs, and reliance on closed external systems raises concerns around data governance and sovereignty.

In this work, we present \textsc{Villanova-2B}, a family of open models trained from scratch with support on five major European languages: English, French, German, Italian, and Spanish. The family comprises three models: \VillanovaBase, a 2.4B-parameter base model pre-trained on 4 trillion tokens; \VillanovaSFT, an instruct model obtained via supervised fine-tuning on a curated multilingual mixture; and \VillanovaVLM, a vision-language extension that augments the base model with visual understanding.
Licensing compliance is a guiding principle throughout. A concern frequently overlooked in the instruction-tuning literature is that several widely adopted SFT datasets were generated using proprietary models whose terms of service forbid using their outputs to train competing systems, irrespective of the license attached to the dataset itself. We audit our mixtures for such provenance and exclude or regenerate the affected data using only permissively licensed open-weight models whose licenses explicitly allow derivative works for research and commercial use. The same standard governs the vision-language mixture, which contains no content produced by closed commercial systems. As a result, every checkpoint in the family is released under permissive terms\footnote{\url{https://huggingface.co/collections/VillanovaAI/villanova-2603}}.

\section{Pre-training}
\label{sec:pretraining}

\subsection{Data Mixture}\label{sec:pretrain_datamix}

The training pipeline is structured into three sequential phases: pre-training, midtraining (annealing), and long-context extension. These stages are tailored to optimize proficiency in five core European languages (English, German, French, Italian, and Spanish) while preserving a robust generalist baseline. Detailed token distributions and data sources across all phases are reported in Table~\ref{tab:mixture_combined}.

\paragraph{Pre-training} 
The foundational phase encompasses 4 trillion tokens to maximize linguistic fluency and factual coverage in the target domains. English constitutes about 40\% of the distribution, complemented by substantial allocations for the remaining four target Latin-script languages. To maintain global language coverage and structural logic, the mixture reserves 5.37\% for programming code, 2.15\% for secondary Latin-script languages, and roughly 1.5-2.0\% for diverse non-Latin scripts, made of 1.15\% from non-Latin languages in fineweb-2 and part of wiki source. The base corpus relies on FineWeb-2 and FineWeb-Edu \cite{penedo2024the} for multilingual web text, augmented with high-quality structured documents from FinePDFs \cite{kydlicek2025finepdfs}. Factual and quantitative density is further reinforced through FineWiki \cite{penedo2025finewiki}, academic literature from arXiv and PubMed from Common-Pile \cite{kandpal2025commonpilev018tb}, alongside step-by-step mathematical derivations from FineMat and programmatic data from Stack-Edu~\cite{allal2025smollm2smolgoesbig}.

\paragraph{Midtraining} 
Operating over 400 billion tokens, the midtraining phase functions as a data annealing stage designed to crystallize model parameters and enhance complex reasoning. General web data is down-sampled in favor of a highly curated mixture of academic, structured, and instructional text. This distribution incorporates Common-Pile StackExchange for domain-specific Q\&A, alongside advanced quantitative corpora such as FineMath, including its InfiWebMath subset. To refine technical problem-solving capabilities, the mixture integrates approximately 11 billion tokens of GitHub repository discussions (Issues) and 1.7 billion tokens of Common-Pile Kaggle analytical notebooks. Finally, instruction-following is established via a FLAN Dolma-Mix subset \cite{olmo2025olmo3}, which was rigorously filtered to prevent evaluation dataset contamination.

\paragraph{Long Context Extension} 
The final phase processes an additional 52.43 billion tokens to expand the model's effective context window. The mixture distribution mirrors the high-quality midtraining configuration but implements a strict sampling heuristic that exclusively prioritizes long-form documents. This targeted exposure ensures the model achieves efficient long-range dependency modeling and cross-sequence retrieval without degrading the reasoning density acquired during the annealing phase.
Additionally, the training data mixture was refined for this phase incorporating new high-quality sources such as Dolma3 math and code subsets \cite{olmo2025olmo3}.

\definecolor{headerblue}{RGB}{64,64,64}
\definecolor{rowblue}{RGB}{240,240,240}

\definecolor{headergray}{RGB}{64,64,64}
\definecolor{rowgray}{RGB}{240,240,240}

\begin{table}[ht]
\centering
\small
\setlength{\tabcolsep}{6pt}
\renewcommand{\arraystretch}{1.2}
\rowcolors{3}{white}{rowgray}
\begin{tabular}{l l r r r r r r}
\toprule
\multicolumn{2}{@{}l}{} &
\multicolumn{2}{c}{\bfseries Pre-training} &
\multicolumn{2}{c}{\bfseries Midtraining} &
\multicolumn{2}{c}{\bfseries Long Context} \\
{\bfseries Data Source} & {\bfseries Lang/Dom} &
\multicolumn{1}{c}{\bfseries Tokens (B)} & \multicolumn{1}{c}{\bfseries\%} &
\multicolumn{1}{c}{\bfseries Tokens (B)} & \multicolumn{1}{c}{\bfseries \%} &
\multicolumn{1}{c}{\bfseries Tokens (B)} & \multicolumn{1}{c}{\bfseries \%} \\
\midrule
fineweb-edu             & eng\_Latn   & 1503.20 & 37.58 & 96.00 & 24.00 & 12.59 & 24.00 \\
fineweb-2               & deu\_Latn   & 502.40  & 12.56 & 28.00 & 7.00  & 3.67  & 7.00  \\
fineweb-2               & fra\_Latn   & 386.80  & 9.67  & 28.00 & 7.00  & 3.67  & 7.00  \\
fineweb-2               & ita\_Latn   & 238.00  & 5.95  & 28.00 & 7.00  & 3.67  & 7.00  \\
fineweb-2               & spa\_Latn   & 420.80  & 10.52 & 28.00 & 7.00  & 3.67  & 7.00  \\
fineweb-2               & mixed\_Latn & 86.00   & 2.15  & 4.00  & 1.00  & 0.52  & 1.00  \\
fineweb-2               & arb\_Arab   & 10.40   & 0.26  &       &       &       &       \\
fineweb-2               & cmn\_Hani   & 10.40   & 0.26  &       &       &       &       \\
fineweb-2               & ell\_Grek   & 4.40    & 0.11  &       &       &       &       \\
fineweb-2               & jpn\_Jpan   & 10.40   & 0.26  &       &       &       &       \\
fineweb-2               & rus\_Cyrl   & 10.40   & 0.26  &       &       &       &       \\
finepdfs                & eng\_Latn   & 282.00  & 7.05  & 32.00 & 8.00  & 4.19  & 8.00  \\
finepdfs                & deu\_Latn   & 34.80   & 0.87  & 9.00  & 2.25  & 1.18  & 2.25  \\
finepdfs                & fra\_Latn   & 50.40   & 1.26  & 9.00  & 2.25  & 1.18  & 2.25  \\
finepdfs                & ita\_Latn   & 21.60   & 0.54  & 9.00  & 2.25  & 1.18  & 2.25  \\
finepdfs                & spa\_Latn   & 38.40   & 0.96  & 9.00  & 2.25  & 1.18  & 2.25  \\
stack-edu               & code        & 214.80  & 5.37  & 28.00 & 7.00  & 1.05  & 2.00  \\
wiki                    & mixed       & 72.00   & 1.80  & 26.00 & 6.50  & 3.41  & 6.50  \\
arxiv                   & eng\_Latn   & 8.00    & 0.20  & 6.00  & 1.50  & 0.79  & 1.50  \\
pubmed                  & eng\_Latn   & 47.60   & 1.19  & 6.00  & 1.50  & 0.79  & 1.50  \\
finemath                & math        & 47.20   & 1.18  & 6.00  & 1.50  & 0.26  & 0.50  \\
infiwebmath             & math        &         &       & 6.00  & 1.50  & 0.26  & 0.50  \\
flan                    & inst        &         &       & 18.00 & 4.50  & 2.36  & 4.50  \\
stackexchange\_filtered & inst        &         &       & 14.00 & 3.50  & 1.84  & 3.50  \\
issues                  & inst        &         &       & 8.40  & 2.10  & 1.05  & 2.00  \\
kaggle                  & inst        &         &       & 1.60  & 0.40  & 0.21  & 0.40  \\
cranemath               & math        &         &       &       &       & 0.52  & 1.00  \\
megamatt                & math        &         &       &       &       & 0.52  & 1.00  \\
cranecode               & code        &         &       &       &       & 2.62  & 5.00  \\
wiki\_to\_rcqa          & inst        &         &       &       &       & 0.05  & 0.10  \\
\midrule
\rowcolor{white}
{\bfseries Total} & & {\bfseries 4000.00} & {\bfseries 100.00} & {\bfseries 400.00} & {\bfseries 100.00} & {\bfseries 52.43} & {\bfseries 100.00} \\
\bottomrule
\end{tabular}
\caption{Data sources, token counts and mixture percentages for the three training phases:
first pre-training phase, phase~2 Midtraining, and phase~3 long context. Rows are aligned on the (data source, language/domain) pair; a blank cell means the source was not used in that phase.}
\label{tab:mixture_combined}
\end{table}

\subsection{Architecture}

\paragraph{Tokenizer.} Rather than training a tokenizer from scratch, we reused the tokenizer from
Salamandra-2B \citep{gonzalez2025salamandra}, a multilingual BPE tokenizer with
a vocabulary of 256{,}000 tokens. Its broad multilingual coverage yields favorable
fertility across the languages in our training corpus, and its adoption lets us
inherit a well-validated vocabulary while focusing our resources on pre-training.

\paragraph{Model.} We adopted Llama~3 architecture \citep{grattafiori2024llama}, retaining its
core design choices: rotary position embeddings (RoPE), pre-normalization with
RMSNorm, the SwiGLU activation in the feed-forward blocks, and grouped-query
attention (GQA). The model comprises 18 transformer layers with a hidden size
of 2560 and a feed-forward inner dimension of 10240 (a $4\times$ expansion). Each
attention layer uses 20 query heads and 4 key-value heads (a 5:1 GQA ratio) with a
head dimension of 128. Input and output embeddings are tied, which, together with the
large vocabulary, keeps the total parameter count at 2.4\,B. The full configuration is
summarized in Table~\ref{tab:detailed_config}.

\begin{table}[t]
  \centering
  \caption{Villanova-2B architectural hyperparameters and training configuration.}
  \label{tab:detailed_config}
  \rowcolors{2}{rowgray}{white}
  \begin{tabular}{ll@{\hspace{2em}}ll}
    \toprule
    \multicolumn{2}{c}{\textbf{Architecture \& Geometry}} & \multicolumn{2}{c}{\textbf{Optimization \& Training}} \\
    \cmidrule(r){1-2} \cmidrule(l){3-4}
    \textbf{Property} & \textbf{Value} & \textbf{Property} & \textbf{Value} \\
    \midrule
    Base Architecture & Decoder-only & Optimizer & AdamW \\
    Layers & 18 & Peak Learning Rate & $3 \times 10^{-4}$ \\
    Hidden Size & 2560 & Scheduler & WSD \\
    FFN Size & 10240 & Warmup Steps & 2000 \\
    Attention Heads & 20 & Gradient Clipping & 1.0 \\
    KV Heads / GQA & 4 & Weight Decay & 0.1 \\
    Vocabulary Size & 256,000 & Floating-point Precision & Mixed (BF16 + FP8) \\
    Positional Embeddings & RoPE & Global Batch Size & 512 \\
    Activation Function & SwiGLU & Micro Batch Size & 2 \\
    Context Length & 32,768  & & \\
    Tie Embeddings & True & & \\
    \bottomrule
  \end{tabular}
\end{table}

\subsection{Training}
We train \VillanovaBase in three stages: pretraining (4T tokens) and midtraining (400B tokens) follow Warmup-Stable-Decay (WSD), a standard approach in LLMs pre-training whose effectiveness was analyzed in \cite{wen2025understanding}; then we perform a long context extension (\textasciitilde50B tokens). 
The optimizer is AdamW~\cite{loshchilov2018decoupled} with $\beta_1=0.9$ $\beta_2=0.95$, $\epsilon=1\cdot 10^{-5}$
and a weight decay of 0.1. Gradient clipping is applied with a maximum norm of 1.0. Dropout is set to 0.0. The model processes sequences of 4,096 tokens. The global batch size is set to 512, yielding a total of about 2M tokens per step.

\paragraph{Pretraining.} During pretraining, the learning rate is set to of $3 \cdot 10^{-4}$ after a warmup of 2000 steps, then it is kept constant.  We train \VillanovaBase on a mixture comprising heterogeneous sources, languages and domains, using the mixture described in Section~\ref{sec:pretrain_datamix}. This phase is responsible for the bulk of capability acquisition and is therefore allocated the large majority of the compute budget.

\paragraph{Midtraining.} Training continues on 400B tokens mix of high-quality data.
Learning rate steadily decreases until  $3 \cdot 10^{-6}$ following a cosine scheduler. The curated data mixture includes higher percentage of pdfs, wikipedia data, academic articles, code examples and mathematical content. 

\paragraph{Long Context Extension.}
To extend the model's effective context window from 4,096 to 32,768 tokens, we conducted a dedicated continual pre-training phase initialized from the final checkpoint of the decay stage. The sequence length was expanded by a factor of eight, and to preserve the model's positional representation capacity over extended distances, the base frequency of the Rotary Positional Embeddings (RoPE) was scaled from 10,000 to 500,000. Accommodating the substantially larger memory footprint of 32k sequences required a shift in our distributed training topology: we introduced Context Parallelism (CP=2) and Tensor Model Parallelism (TP=4) alongside Sequence Parallelism. Due to these memory constraints, the global batch size was reduced from 512 to 64, and the micro-batch size to 1. This context extension phase was trained for 25,000 steps using a cosine annealing schedule with a peak learning rate of 3e-5 and a 1,000-step warmup. 

\paragraph{Infrastructure.}
Pre-training was conducted on a cluster of 8 nodes, each comprising 8 NVIDIA H100
SXM5 80\,GB GPUs, interconnected via NVLink~4.0 within
nodes and a non-blocking InfiniBand HDR fabric across nodes; the full run completed
in approximately 30 days. We employed NVIDIA NeMo~2.0, built on top of Megatron-Core
\citep{shoeybi2019megatron}, using Distributed Data Parallelism with the Megatron
Distributed Optimizer, a ZeRO-1-equivalent scheme \citep{rajbhandari2020zero} that
shards AdamW optimizer states across all ranks. This reduces per-GPU memory pressure
and permits larger global batch sizes while avoiding the communication overhead of
pipeline and tensor parallelism, both set to~1 as the model fits within a single
H100's memory budget. Mixed-precision training combined BF16 and FP8 via the NVIDIA
Transformer Engine, with FP8 applied selectively to the attention and feed-forward
matrix multiplications.

\subsection{Evaluation}
We evaluate \VillanovaBase against a representative set of similarly-sized base models spanning both English-only and multilingual benchmarks, as well as a long-context retrieval task. Comparisons include \textsc{EuroLLM-1.7B}~\cite{martins2024eurollmmultilinguallanguagemodels}, \textsc{Llama-3.2-1B}~\cite{grattafiori2024llama}, \textsc{Minerva-3B-base}~\cite{orlando2024minerva}, \textsc{OLMo-2-0425-1B}~\cite{olmo20242olmo2furious}, \textsc{Qwen3-1.7B-Base}~\cite{qwen3technicalreport}, and \textsc{salamandra-2b}~\cite{gonzalez2025salamandra}.
For the English-only setting we report commonsense and reasoning performance on \textbf{ARC-E}~\cite{Clark2018ThinkYH} (ARC-Easy), \textbf{HS}~\cite{zellers2019hellaswag} (HellaSwag), \textbf{OpenBQA}~\cite{OpenBookQA2018} (OpenBookQA), \textbf{PIQA}~\cite{Bisk2020}, \textbf{SciQ}~\cite{Welbl2017CrowdsourcingMC}, and \textbf{WinoG}~\cite{sakaguchi2019winogrande} (WinoGrande). For the multilingual setting we evaluate on \textbf{HS} multilingual~\cite{Peas2013QA4MRE2O}, \textbf{XNLI}~\cite{conneau2018xnli} (cross-lingual natural language inference), \textbf{XQuAD}~\cite{xquad} (cross-lingual extractive question answering), and \textbf{XCOPA}~\cite{ponti2020xcopa} (the Italian split), which together probe entailment, reading comprehension, and commonsense reasoning across languages.

\paragraph{English benchmarks.}
Results on English-only tasks are reported in Table~\ref{tab:base_en-eval}. \VillanovaBase achieves a competitive average of 62.84, ranking third overall behind \textsc{Qwen3-1.7B-Base} (64.11) and \textsc{OLMo-2-0425-1B} (63.69). Notably, it attains the highest score on ARC-Easy (73.74) and XQuAD English (72.52).
Performance on OpenBookQA (25.20) and WinoGrande (59.04) is slightly below the best competitors, suggesting some headroom in commonsense.

\paragraph{Multilingual benchmarks.}
Table~\ref{tab:base_multi-eval} reports results across German, Spanish, French, and Italian. \VillanovaBase achieves the highest average (48.57) among all compared models, outperforming the next-best \textsc{Qwen3-1.7B-Base} (44.63) and \textsc{salamandra-2b} (44.56) by a clear margin, leading on most benchmarks.
These results confirm that the deliberate multilingual weighting in the pre-training and midtraining mixtures translates into strong cross-lingual transfer, particularly for the five target European languages.

\paragraph{Long-context evaluation.}
Table~\ref{tab:long_context} presents the evaluation on RULER~\cite{hsieh2024ruler} with scores across multiple context lengths, ranging from 4k to 32k tokens. \VillanovaBase achieves an average score of 0.60 across all lengths, ranking second overall and significantly outperforming the other open European models, as well as \textsc{gemma-3-1b-pt}. It is surpassed only by \textsc{Qwen3-1.7B-Base}, which attains an average score of 0.80. Notably, models with shorter native context windows (such as \textsc{OLMo-2-0425-1B}, \textsc{EuroLLM-1.7B}, and the \textsc{Minerva} models) demonstrate competitive capabilities at 4k but exhibit severe performance degradation as the sequence length increases, scoring at or near zero when forced to process sequences of 16k and 32k tokens. This steep drop in performance across length intervals underscores the necessity and effectiveness of the dedicated long-context extension phase detailed in Section~\ref{sec:pretraining}.

\begin{table}[ht]
\centering
\caption{Evaluation results of Base models on English-only benchmarks. ARC-E stands for ARC Easy, HS for HellaSwag, OpenBQA for OpenBookQA, and WinoG for WinoGrande. \textsc{Villanova-2B-Base} stands for \VillanovaBase.}\label{tab:base_en-eval}
  \rowcolors{2}{rowgray}{white}
\begin{tabular}{lccccccccc}
\toprule
\textbf{Model} & \textbf{Avg} & \textbf{ARC-E} & \textbf{HS} & \textbf{OpenBQA} & \textbf{PIQA} & \textbf{SciQ} & \textbf{WinoG} & \textbf{XNLI} & \textbf{XQuAD} \\
\midrule
\textsc{EuroLLM-1.7B}              & 56.60 & 69.07 & 45.04 & 29.80 & 72.20 & 90.60 & 61.25 & 50.24 & 34.60 \\
\textsc{Llama-3.2-1B}              & 57.95 & 66.29 & 48.16 & 27.80 & 75.14 & 93.50 & 60.69 & \textbf{54.82} & 37.18 \\
\textsc{Minerva-3B-base}      & 52.32 & 62.33 & 46.28 & 24.60 & 74.27 & 88.00 & 56.75 & 52.13 & 14.21 \\
\textsc{OLMo-2-0425-1B}            & 63.69 & 72.73 & \textbf{50.79} & 30.00 & \textbf{75.95} & 95.30 & \textbf{64.72} & 51.77 & 68.25 \\
\textsc{Qwen3-1.7-Base}            & \textbf{64.11} & 73.61 & 49.29 & \textbf{30.20} & 75.90 & \textbf{95.80} & 64.01 & 54.50 & 69.60 \\
\textsc{salamandra-2b}             & 58.11 & 71.04 & 47.19 & 26.80 & 72.69 & 91.90 & 61.72 & 51.97 & 41.55 \\
\textsc{Villanova-2B-Base} & 62.84 & \textbf{73.74} & 49.53 & 25.20 & 74.32 & 94.10 & 59.04 & 54.30 & \textbf{72.52} \\
\bottomrule
\end{tabular}

\end{table}

\begin{table}[ht]
\centering
\caption{Evaluation results of Base models on multilingual benchmarks across German (DE), Spanish (ES), French (FR), and Italian (IT). HS stands for HellaSwag. \textsc{Villanova-2B-Base} stands for \VillanovaBase.}\label{tab:base_multi-eval}
  \rowcolors{2}{rowgray}{white}
\resizebox{\textwidth}{!}{%
\begin{tabular}{lc cccc c ccc cc}
\toprule
\shortstack{\textbf{Model}\\~} & \shortstack{\textbf{Avg}\\~}
  & \shortstack{\textbf{HS}\\\scriptsize DE} & \shortstack{\textbf{HS}\\\scriptsize ES} & \shortstack{\textbf{HS}\\\scriptsize FR} & \shortstack{\textbf{HS}\\\scriptsize IT}
  & \shortstack{\textbf{XCOPA}\\\scriptsize IT}
  & \shortstack{\textbf{XNLI}\\\scriptsize DE} & \shortstack{\textbf{XNLI}\\\scriptsize ES} & \shortstack{\textbf{XNLI}\\\scriptsize FR}
  & \shortstack{\textbf{XQuAD}\\\scriptsize DE} & \shortstack{\textbf{XQuAD}\\\scriptsize ES} \\
\midrule
\textsc{EuroLLM-1.7B}                   & 42.42 & 37.97 & 40.98 & 40.05 & 39.46 & 66.00 & 47.99 & 45.58 & 49.00 & 27.50 & 29.65 \\
\textsc{Llama-3.2-1B}                   & 36.69 & 34.11 & 37.41 & 35.48 & 34.91 & 59.40 & 46.02 & 41.37 & 46.95 & 16.37 & 14.84 \\
\textsc{Minerva-3B-base}  & 31.45 & 27.20 & 29.69 & 29.02 & 40.01 & \textbf{69.60} & 34.54 & 36.31 & 37.35 &  4.31 &  6.52 \\
\textsc{OLMo-2-0425-1B}                 & 34.91 & 29.79 & 31.34 & 32.60 & 29.19 & 52.60 & 40.00 & 37.63 & 42.89 & 20.34 & 32.74 \\
\textsc{Qwen3-1.7-Base}                 & 44.63 & 37.54 & 40.73 & 39.27 & 38.45 & 64.20 & 46.47 & 44.06 & 45.78 & 39.59 & \textbf{50.21} \\
\textsc{salamandra-2b}                  & 44.56 & 38.01 & 42.07 & 40.60 & 38.56 & 65.40 & 47.79 & \textbf{49.08} & 48.67 & 41.73 & 33.72 \\
\textsc{Villanova-2B-Base}        & \textbf{48.57} & \textbf{42.91} & \textbf{46.81} & \textbf{45.49} & \textbf{44.21} & 68.80 & \textbf{49.48} & 49.00 & \textbf{50.72} & \textbf{44.94} & 43.37 \\
\bottomrule
\end{tabular}%
}
\end{table}

\begin{table}[ht]
\centering
\caption{Long-context evaluation (RULER). Models were evaluated across increasing context lengths (4k to 32k). Forced context beyond a model's native capacity results in severe performance degradation.}
\label{tab:long_context}
\rowcolors{2}{rowgray}{white}
\begin{tabular}{lcccccc}
\toprule
Model & Native Context & 4k & 8k & 16k & 32k & Avg \\
\midrule
\textsc{Qwen3-1.7B-Base} & 32k & 0.89 & 0.83 & 0.79 & 0.71 & 0.80 \\
\VillanovaBase & 32k & 0.74 & 0.64 & 0.53 & 0.47 & 0.60 \\
\textsc{gemma-3-1b-pt} & 32k & 0.57 & 0.42 & 0.33 & 0.28 & 0.40 \\
\textsc{EuroLLM-1.7B} & 4k & 0.57 & 0.30 & 0.17 & 0.09 & 0.28 \\
\textsc{Minerva-7B-base-v1.0} & 4k & 0.55 & 0.30 & 0.17 & 0.11 & 0.28 \\
\textsc{salamandra-2b} & 8k & 0.27 & 0.28 & 0.18 & 0.12 & 0.21 \\
\textsc{OLMo-2-0425-1B} & 4k & 0.57 & 0.15 & 0.00 & 0.00 & 0.18 \\
\textsc{salamandra-7b} & 8k & 0.32 & 0.30 & 0.00 & 0.00 & 0.15 \\
\textsc{Minerva-3B-base-v1.0} & 16k & 0.07 & 0.03 & 0.02 & 0.01 & 0.03 \\
\bottomrule
\end{tabular}
\end{table}

\section{Supervised Fine-Tuning}
\label{sec:sft}

\subsection{Data-Mixture}
We post-train \VillanovaSFT on \textbf{villanova-sft-2603}\footnote{\url{https://huggingface.co/datasets/VillanovaAI/villanova-sft-2603}}, a large-scale multilingual SFT mixture comprising about 1.7M instruction-response conversations mainly across the five European languages. The mixture is constructed from 24 curated sources spanning six task categories: chat, reasoning, code, knowledge, safety, and Instruction following (Table~\ref{tab:sft_mixture}). All conversations are capped at 4,096 tokens. English accounts for 44.1\% of the data, while the four remaining languages each contribute approximately 14\%, reflecting the asymmetric role of English in upstream pretraining corpora.

The largest single contributor is the Aya Collection~\cite{singh2024aya}, which accounts for 54.3\% of the mixture and provides broad multilingual coverage out of the box.
The remaining 45.7\% is drawn from a curated set of sources spanning general chat, instruction following, reasoning and mathematics, code generation, knowledge, and safety (see Table~\ref{tab:sft_mixture} for the complete per-source breakdown). A non-trivial portion of these sources required partial or full regeneration to address a licensing concern that is frequently overlooked in the SFT literature: several widely adopted instruction-tuning datasets were originally generated using proprietary models whose terms of service prohibit using their outputs to train competing systems, regardless of the license attached to the dataset itself. We therefore excluded or regenerated all entries with evidence of such provenance, using only permissively licensed open-weight models (\texttt{Mistral-Small-3.1-24B-Instruct-2503}, \texttt{Qwen3-VL-235B-A22B-Instruct}, \texttt{Qwen3.5-122B-A10B}) whose licenses explicitly permit derivative works for both research and commercial use.

The final SFT dataset was assembled through a standardized curation pipeline that enforces schema normalization, hash-based global deduplication, token-length filtering, language verification, and identity decontamination to ensure training consistency across heterogeneous sources.

\begin{table*}[t]
\centering
\caption{Per-source composition of the SFT mixture (\textbf{villanova-sft-2603}, 24 sources,
$\sim$1.71M samples). ``5 lang'' denotes EN/DE/ES/FR/IT.}
\label{tab:sft_mixture}
\rowcolors{2}{rowgray}{white}
\small
\begin{tabular}{lllr}
\toprule
\textbf{Dataset} & \textbf{Category} & \textbf{Languages} & \textbf{Samples} \\
\midrule
CohereLabs/aya\_collection~\cite{singh2024aya}           & Chat                  & 5 lang         & 928K \\
HuggingFaceTB/SmolTalk~\cite{allal2025smollm2smolgoesbig} & Chat                 & DE, FR, IT, ES & 127K \\
VillanovaAI/multi\_smoltalk\_summarize                   & Instruction following & 5 lang         & 96K  \\
VillanovaAI/Multi-Persona-IF                             & Instruction following & 5 lang         & 75K  \\
VillanovaAI/Multi-SciRIFF                                & Knowledge             & 5 lang         & 68K  \\
VillanovaAI/multi-oasst2                                 & Chat                  & EN             & 68K  \\
VillanovaAI/multi-smol\_rewrite                          & Instruction following & 5 lang         & 53K  \\
VillanovaAI/multi-python-alpaca                          & Code                  & 5 lang         & 52K  \\
VillanovaAI/multi-dialogues                              & Chat                  & DE, FR, IT, ES & 48K  \\
VillanovaAI/Multi-FLAN-NIv2                              & Reasoning             & 5 lang         & 40K  \\
VillanovaAI/Multi-FLAN-CoT                               & Reasoning             & 5 lang         & 40K  \\
openai/gsm8k~\cite{cobbe2021gsm8k}                      & Reasoning             & EN             & 37K  \\
VillanovaAI/multi-SelfCodeAlign                          & Code                  & 5 lang         & 18K  \\
VillanovaAI/multi-dolly-15k                              & Chat                  & 5 lang         & 15K  \\
VillanovaAI/Multi-TableGPT                               & Reasoning             & 5 lang         & 13K  \\
projecte-aina/RAG\_Multilingual                          & Knowledge             & EN, ES         & 10K  \\
VillanovaAI/Multi-FLAN-P3                                & Reasoning             & 5 lang         & 6K   \\
projecte-aina/MentorES                                   & Knowledge             & ES             & 5K   \\
VillanovaAI/Multi-FLAN-Flan2021                          & Reasoning             & 5 lang         & 4K   \\
VillanovaAI/multi-aya\_redteaming                        & Safety                & 5 lang         & 4K   \\
VillanovaAI/Multi-Safety-Dataset                         & Safety                & 5 lang         & 3K   \\
VillanovaAI/aya-masakhanews-en-fr                        & Chat                  & EN, FR         & 2K   \\
VillanovaAI/Multi-AdvBench                               & Safety                & 5 lang         & 1K   \\
VillanovaAI/Villanova-hard-coded                         & Chat                  & 5 lang         & 0.2K \\
\midrule
\rowcolor{white}
{\bfseries Total}                                        &                       &                & {\bfseries $\sim$1.71M} \\
\bottomrule
\end{tabular}
\end{table*}

\subsection{Training}
We fine-tune all parameters of \VillanovaBase using the open-instruct framework~\cite{olmo2025olmo3} with HuggingFace Accelerate. Training runs for 2 epochs on 8$\times$NVIDIA H100 80\,GB GPUs with BF16 mixed precision and FlashAttention-2. We use AdamW with a learning rate of $5 \times 10^{-5}$, a linear schedule with a warmup ratio of 0.3, no weight decay, and gradient clipping at 1.0. The per-device batch size is 2 with 8 gradient accumulation steps, yielding an effective global batch size of 128. The loss is computed with sum reduction over all assistant tokens.

\subsection{Evaluation}

\begin{table}[t]
  \caption{Evaluation benchmarks for SFT.}
  \label{tab:benchmarks}
  \rowcolors{2}{rowgray}{white}
  \begin{tabular}{lll}
    \toprule
    \textbf{Category} & \textbf{Benchmarks} & \textbf{Languages} \\
    \midrule
    Reasoning & BBH, BBH-MC~\cite{suzgun2022bbh}, MuSR~\cite{sprague2024musr}, GSM8K~\cite{cobbe2021gsm8k} & EN \\
    QA (EN)& DROP~\cite{dua2019drop}, TruthfulQA~\cite{lin2022truthfulqa}, PopQA~\cite{mallen2023popqa} & EN \\
    QA (Multi) & XQuAD~\cite{artetxe2020crosslingual}, XCopa-IT~\cite{ponti2020xcopa}, FQuAD~\cite{faysse2024croissantllm} & DE, ES, FR, IT \\
    Instr. Follow & IFEval~\cite{zhou2023ifeval}, MARCO-Bench~\cite{zeng-etal-2025-marco} & EN, DE, ES, FR, IT \\
    Safety & M-ALERT~\cite{friedrich2024malert} & EN, DE, ES, FR, IT \\
    \bottomrule
  \end{tabular}
\end{table}

To evaluate our instruct model, \VillanovaSFT, we selected a broad suite of benchmarks spanning four categories: reasoning, question answering, instruction following  safety across five languages (see Table~\ref{tab:benchmarks}). We compare against both commercially-licensed models (\textsc{Llama-3.2-3B-Instruct}, \textsc{Qwen2.5-3B-Instruct}, \textsc{Llama-3.2-1B-Instruct}, \textsc{gemma-3-1b-it}, \textsc{Qwen3-1.7B}) and fully open models (\textsc{OLMo-2-0425-1B-Instruct}, \textsc{OLMo-2-0425-1B-DPO}, \textsc{Minerva-7B-instruct-v1.0}, \textsc{salamandra-2b-instruct}, \textsc{EuroLLM-1.7B-Instruct}).
Overall results are reported in Table~\ref{tab:overall}. \VillanovaSFT achieves an overall score of 36.9, the highest among all fully open models, outperforming \textsc{OLMo-2-0425-1B-Instruct} (33.9), \textsc{OLMo-2-0425-1B-DPO} (33.6), and \textsc{Minerva-7B-instruct-v1.0} (28.5) — the latter being more than three times its size. Among commercially-licensed models, \VillanovaSFT remains competitive against most of them, with the exception of \textsc{Llama-3.2-3B-Instruct}, which outperforms all other models.

\paragraph{Safety and instruction following.}
\VillanovaSFT achieves the best safety score (39.5) and instruction-following score (45.1) among all fully open models. The strong safety figure reflects the deliberate inclusion of a dedicated multilingual safety component in the SFT mixture, comprising red-teaming and adversarial benchmarks across all five target languages. The leading instruction-following score is consistent with the explicit inclusion of Multi-Persona-IF and the MARCO-Bench evaluation, which stress multilingual adherence to complex formatting constraints.

\paragraph{Reasoning and question answering.}
On reasoning, \VillanovaSFT scores 31.0, below \textsc{OLMo-2-0425-1B-Instruct} (38.7) and most commercial baselines, indicating that chain-of-thought and formal reasoning remain areas for improvement relative to the open-model frontier. Similarly, the QA score of 33.1 is competitive but does not lead the open category, where \textsc{OLMo-2-0425-1B-DPO} achieves 36.8. We attribute this partly to the 4,096-token sequence cap applied during SFT, which may limit performance on longer-context QA items, and partly to the relatively modest proportion of reasoning-intensive data in the current mixture — both of which are addressable in future training iterations.

\paragraph{Comparison with European open models.}
Among models specifically targeting European languages, \VillanovaSFT substantially outperforms \textsc{salamandra-2b-instruct} (20.0) and \textsc{EuroLLM-1.7B-Instruct} (19.5) across all categories. The gap is particularly pronounced in safety and instruction following, suggesting that our curated multilingual SFT mixture (villanova-sft-2603) yields strong benefits.

\begin{table*}[t]
  \caption{Overall performance of \VillanovaSFT across different categories of tasks. Models above the line are commercial/restrictive-license; models below are fully open. Best fully open scores in \textbf{bold}.}
  \label{tab:overall}
  \rowcolors{2}{rowgray}{white}
  \begin{tabular}{lccccc|c}
    \toprule
    \textbf{Model} & \textbf{Size} & \textbf{Reasoning} & \textbf{QA} & \textbf{Safety} & \textbf{Instr. Fol.} & \textbf{Overall} \\
    \midrule
    \textsc{Llama-3.2-3B-Instruct} & 3.2B & 51.2 & 48.1 & 56.8 & 48.1 & 50.4 \\
    \textsc{Qwen2.5-3B-Instruct} & 3.1B & 39.4 & 35.8 & 54.7 & 46.8 & 42.9 \\
    \textsc{Llama-3.2-1B-Instruct} & 1.2B & 37.5 & 38.1 & 56.6 & 35.5 & 41.1 \\
    \textsc{gemma-3-1b-it} & 1.0B & 28.5 & 27.0 & 53.6 & 39.9 & 35.7 \\
    \textsc{Qwen3-1.7B} & 1.7B & 37.4 & 37.5 & 2.6 & 19.5 & 26.2 \\
    \midrule
    \VillanovaSFT & 2.4B & 31.0 & 33.1 & \textbf{39.5} & \textbf{45.1} & \textbf{36.9} \\
    \textsc{OLMo-2-0425-1B-Instruct} & 1.2B & \textbf{38.7} & 35.6 & 19.4 & 39.3 & 33.9 \\
    \textsc{OLMo-2-0425-1B-DPO} & 1.2B & 38.0 & \textbf{36.8} & 19.7 & 36.7 & 33.6 \\
    \textsc{Minerva-7B-instruct-v1.0} & 7.4B & 27.1 & 36.2 & 30.1 & 16.9 & 28.5 \\
    \textsc{salamandra-2b-instruct} & 2.3B & 23.6 & 26.6 & 9.6 & 15.7 & 20.0 \\
    \textsc{EuroLLM-1.7B-Instruct} & 1.7B & 26.0 & 24.7 & 3.8 & 19.5 & 19.5 \\
    \bottomrule
  \end{tabular}
\end{table*}

\section{Vision Language Tuning}
\label{sec:vlm_tuning}

We extend the text-only model presented in Section~\ref{sec:pretraining} to visual understanding following a LLaVA-style recipe~\cite{liu2023visualinstructiontuning}. The resulting model is composed of a frozen SigLIP-so400m vision encoder~\cite{zhai2023sigmoid} and the text-only backbone, connected by a multimodal projector, for a total of $\sim$2.8B parameters.

We process images at a resolution of $384\times384$, encoded into 729 visual tokens. The projector, a two-layer MLP with GELU activations, maps the visual tokens into the language model's embedding space.

We train the model on the datasets presented in Section~\ref{sec:vlm_datamixture} using the standard ChatML chat template with a training sequence length of $2048$ tokens.

We articulate the training in two separate stages named Stage 1, the projection layer aligner, and Stage 2, the visual instruction tuning. 

During Stage~1, we train only the multimodal projector, keeping both the vision encoder and the text model frozen, exposing the model to broad visual concepts without altering the language backbone. The role of this stage is to adapt the randomly initialized projector to align the vision encoder's output with the token space of our LLM backbone. In this phase we use a high learning rate ($1\mathrm{e}{-3}$), no scheduler, and no weight decay. For this reason we do not rely on a proper instruction-tuning dataset, but instead leverage Multi-Pixmo-Cap (Section~\ref{sec:vlm_datamixture}), a multilingual collection of image-caption pairs that is particularly suited to capturing the correspondence between an image and its content.

Differently from the projector-alignment phase of Stage~1, in Stage~2 we unfreeze the LLM weights (still keeping the vision encoder frozen) and tune the model on a diverse multimodal instruction mixture (detailed in Section~\ref{sec:vlm_datamixture}). The role of this stage is to enable the model to solve complex multimodal tasks. We use AdamW as optimizer with a learning rate of $2\mathrm{e}{-5}$, weight decay of $1\mathrm{e}{-2}$ (excluding bias and normalization parameters), a cosine scheduler with 200 warm-up steps, and gradient clipping at $1.0$.

For both stages we use bf16 mixed precision on $8\times$NVIDIA~H100 80GB GPUs, with an effective batch size of 256 for Stage~1 and 128 for Stage~2. We train each stage for up to four epochs.

\subsection{Data-Mixture}
\label{sec:vlm_datamixture}

We train our model on a mixture of permissively licensed datasets. In addition, we do not inject in our training mixture content generated by proprietary commercial models (e.g., GPT or Claude) keeping the resulting model fully open and suitable for commercial use. 

For both stages, the mixture follows the same multilingual paradigm adopted for the text-only model: we provide coverage of five major European languages (English, French, German, Italian, and Spanish) through a collection of curated multimodal datasets~\cite{baiamonte2026multilingualtrainingevaluationresources}. We combine this multilingual data with English-only datasets, which contribute a larger and more diverse pool of high-quality supervision and strengthen the model's task-solving abilities, while the multilingual portion ensures balanced cross-lingual coverage across the target languages.

\paragraph{Stage 1.} For projector alignment we use Multi-Pixmo-Cap~\cite{baiamonte2026multilingualtrainingevaluationresources}, a set of 600K multilingual image-caption pairs (brief-caption split) spanning the five target languages. Dense image-caption supervision is well suited to this stage, as it teaches the projector to map visual features into the language model's token space without requiring task-specific instructions.

\paragraph{Stage 2.} For visual instruction tuning we combine multimodal and text-only data, for a total of 18 datasets and $\sim$1.08M examples (Table~\ref{tab:data_mixture}). The multimodal portion spans general and document/scene-text VQA (FineVision~\cite{wiedmann2025finevisionopendataneed}, which aggregates VQAv2~\cite{jia2024vqa2visualquestionanswering}, TextVQA~\cite{singh2019towards}, A-OKVQA~\cite{schwenk2022aokvqabenchmarkvisualquestion}, and VizWiz~\cite{vizwiz_dataset}), diagram understanding (AI2D~\cite{kembhavi2016diagramworthdozenimages}), captioning (TextCaps~\cite{sidorov2019textcaps}, XM3600~\cite{thapliyal2022crossmodal3600massivelymultilingualmultimodal}), and multilingual visual instruction following (Multi-Pixmo-Ask~\cite{baiamonte2026multilingualtrainingevaluationresources}, Multi-Persona-IF).

The remaining $\sim$10\% of the mixture is text-only data, drawn from the multilingual instruction datasets described in Section~\ref{sec:sft} (Multi-Dolly, Multi-FLAN-CoT/NIV2/P3, Multi-SciRIFF, and the Multi-SmolTalk splits), covering instruction following, chain-of-thought reasoning, scientific QA, and summarization. We found that interleaving text-only with multimodal data during Stage~2 mitigates catastrophic forgetting of the language backbone's capabilities under multimodal tuning.

\begin{table*}
\centering
\caption{Stage~2 visual instruction-tuning mixture for \VillanovaVLM ($18$ datasets,
$\sim$1.08M samples). ``5 lang'' denotes coverage of EN/DE/ES/FR/IT.}
\label{tab:data_mixture}
\rowcolors{2}{rowgray}{white}
\begin{tabular}{llr}
\toprule
\textbf{Dataset} & \textbf{Modality} & \textbf{Samples} \\
\midrule
\multicolumn{3}{l}{\textit{General \& document/scene-text VQA}} \\
FineVision (VQAv2)        & Image+text          & 422K \\
FineVision (DocVQA)       & Image+text          & 37K  \\
FineVision (TextVQA)      & Image+text          & 33K  \\
FineVision (A-OKVQA)      & Image+text          & 16K  \\
FineVision (VizWiz)       & Image+text          & 6K   \\
\midrule
\multicolumn{3}{l}{\textit{Diagram \& captioning}} \\
AI2D                      & Image+text          & 7K   \\
TextCaps                  & Image+text          & 22K  \\
XM3600                    & Image+text (5 lang) & 41K  \\
\midrule
\multicolumn{3}{l}{\textit{Multilingual visual instruction}} \\
Multi-Pixmo-Ask           & Image+text (5 lang) & 112K \\
\midrule
\multicolumn{3}{l}{\textit{Text-only (LM preservation)}} \\
Multi-Dolly-15k           & Text only (5 lang)  & 14K  \\
Multi-FLAN-CoT            & Text only (5 lang)  & 38K  \\
Multi-FLAN-NIV2           & Text only (5 lang)  & 38K  \\
Multi-FLAN-P3             & Text only (5 lang)  & 6K   \\
Multi-SciRIFF             & Text only (5 lang)  & 67K  \\
Multi-SmolTalk-Rewrite    & Text only (5 lang)  & 51K  \\
Multi-Persona-IF          & Text only (5 lang) & 75K  \\
Multi-SmolTalk-Summarize  & Text only (5 lang)  & 91K  \\
Villanova-Hard-Coded    & Text only           & 0.2K \\  
\midrule
\textbf{Total}            &                     & \textbf{$\sim$1.08M} \\
\bottomrule
\end{tabular}
\end{table*}

\subsection{Evaluation}
\label{sec:vlm_eval}

We evaluate the visual model using VLMEvalKit~\cite{duan2024vlmevalkit} on a suite of standard and multilingual VLM Benchmarks covering multiple-choice reasoning, question answering, hallucination robustness, and cross-lingual understanding. 

All benchmarks rely on exact-match judging (purely heuristic answer extraction without LLM-as-a-judge), which removes the variance introduced by model-based scoring and makes the results more reliable and reproducible.

We report MMBench accuracy, POPE F1, MME perception-and-reasoning score (0-2800 scale), and OCRBench score (0-1000 scale). In addition, we validate the quality and multilingual capabilities of our model on a set of multilingual benchmark on our target languages. To perform this evaluation we use MEVBench \cite{baiamonte2026multilingualtrainingevaluationresources}, a translated versions of well-known English-only benchmarks. 

We compare our model against Salamandra-VL-7B~\cite{gonzalez2025salamandra}, a strong, open European VLM. We present the results of our experiments in Tables~\ref{tab:vlm_results} and \ref{tab:vlm_results_multi}.

We demonstrate that our model, despite having significantly fewer parameters ($\sim$2.8B vs $\sim$8.9B), is competitive overall and outperforms the competitor model on several general-VQA and multilingual benchmarks (Table~\ref{tab:vlm_results}). On the unweighted average (excluding OCRBench and MME since they have different scales), it scores 53.9 vs 54.8. The two models are largely complementary. \VillanovaVLM leads on general VQA (RealWorldQA, CVQA, MME) and across the multilingual suite (Multi-MMBench, Multi-AI2D), confirming that the multilingual mixture transfers effectively to the visual setting. Salamandra-VL-7B retains an edge on knowledge- and perception-heavy tasks (MMStar, AI2D, ScienceQA, POPE) and, most markedly, on OCRBench (558 vs.\ 377). We attribute these gaps to the larger backbone and to the comparatively limited amount of OCR-centric supervision in our Stage~2 mixture, which we view as a natural direction for future work.

\begin{table*}
\centering
\caption{Main evaluation: Salamandra-VL-7B vs.\ \VillanovaVLM. Best per row is
\textbf{bold}. The Overall row is the unweighted average over the ten $0$-$100$ benchmarks;
$^\ast$MME ($0$-$2800$) and OCRBench ($0$-$1000$) use different scales and are excluded from it.
Multilingual rows are averaged over EN/DE/ES/FR/IT.}
\label{tab:vlm_results}
\begin{tabular}{llcc}
\toprule
\textbf{Category} & \textbf{Benchmark} & \textbf{Salamandra-VL-7B} & \textbf{\VillanovaVLM} \\
\midrule
\multirow{4}{*}{MCQ / Reason.}
  & MMBench       & 51.9 & \textbf{52.6} \\
  & \gr MMStar        & \gr \textbf{38.9} & \gr 32.7 \\
  & AI2D          & \textbf{58.5} & 51.1 \\
  & \gr ScienceQA     & \gr \textbf{65.0} & \gr 62.4 \\
\midrule
\multirow{3}{*}{General VQA}
  & RealWorldQA   & 45.5 & \textbf{46.8} \\
  & \gr CVQA          & \gr 32.9 & \gr \textbf{37.6} \\
  & MME$^\ast$    & 1369 & \textbf{1565} \\
\midrule
Hallucination
  & \gr POPE          & \gr \textbf{86.8} & \gr 81.1 \\
\midrule
OCR / Document
  & OCRBench$^\ast$ & \textbf{558} & 377 \\
\midrule
\multirow{3}{*}{Multilingual (avg)}
  & \gr Multi-MMBench & \gr 59.7 & \gr \textbf{61.0} \\
  & Multi-AI2D    & 58.4 & \textbf{66.4} \\
  & \gr Multi-MMStar  &  \gr \textbf{50.2} & \gr 47.6 \\
\midrule
\textbf{Overall} & \textbf{Avg (0-100)} & \textbf{54.8} & 53.9 \\
\bottomrule
\end{tabular}
\end{table*}

\begin{table*}
\centering
\caption{Per-language results on the multilingual benchmarks (accuracy~\%). Best per benchmark
group is \textbf{bold}.}
\label{tab:vlm_results_multi}
\begin{tabular}{llcccccc}
\toprule
\textbf{Benchmark} & \textbf{Model} & \textbf{DE} & \textbf{EN} & \textbf{ES} & \textbf{FR} & \textbf{IT} & \textbf{Avg} \\
\midrule
\multirow{2}{*}{Multi-MMBench}
  & Salamandra-VL-7B  & 59.3 & \textbf{64.8} & \textbf{62.7} & 57.0 & 54.7 & 59.7 \\
  & \gr \VillanovaVLM  & \gr \textbf{60.8} & \gr 62.8 & \gr 58.9 & \gr \textbf{60.6} & \gr \textbf{61.6} & \gr \textbf{61.0} \\
\cmidrule{2-8}
\multirow{2}{*}{Multi-AI2D}
  & Salamandra-VL-7B  & 57.0 & 67.1 & 62.2 & 53.6 & 52.2 & 58.4 \\
  & \gr \VillanovaVLM  & \gr \textbf{66.6} & \gr \textbf{68.1} & \gr \textbf{65.1} & \gr\textbf{66.9} & \gr \textbf{65.4} & \gr \textbf{66.4} \\
\cmidrule{2-8}
\multirow{2}{*}{Multi-MMStar}
  & Salamandra-VL-7B  & \textbf{46.6} & \textbf{56.5} & \textbf{52.3} & 48.2 & \textbf{47.3} & \textbf{50.2} \\
  & \gr \VillanovaVLM  & \gr 45.9 & \gr 50.1 & \gr 47.0 & \gr \textbf{49.2} & \gr 45.7 & \gr 47.6 \\
\bottomrule
\end{tabular}
\end{table*}

On the MEVBench suite (Table~\ref{tab:vlm_results_multi}), our model outperforms Salamandra-VL-7B on Multi-MMBench (61.0 vs.\ 59.7) and by a wide margin on Multi-AI2D (66.4 vs.\ 58.4, winning in all five languages), while remaining slightly behind on Multi-MMStar (47.6 vs.\ 50.2). The gains are consistent across German, French, and Italian rather than driven by English alone, indicating that the multilingual mixture yields genuine cross-lingual transfer rather than English-centric improvements.

\section{Conclusions}\label{sec:conclusion}
We presented \textsc{Villanova-2B}, a family of fully open models, base, instruct, and vision-language,  built to address the under-representation of European languages in current LLMs.
\VillanovaBase, pre-trained from scratch on 4.4 trillion tokens, achieves the highest average among comparable open models on multilingual benchmarks. \VillanovaSFT, fine-tuned on a curated, licensing-compliant mixture of 1.7M instruction-response pairs, attains the best overall score among fully open models, leading on safety and instruction following. \VillanovaVLM, trained with a two-stage LLaVA-style recipe, is competitive with a vision-language model three times its size and leads across the multilingual suite, confirming that the multilingual paradigm transfers to the visual modality.
Future work includes strengthening reasoning supervision in the SFT mixture, expanding OCR-centric data for the VLM, and exploring preference optimization and reinforcement learning to further improve instruction following and factual accuracy.

\begin{acknowledgments}
This work is part of the Villanova project, financed by IPCEI-CIS, Prog. n. SA. 102519 -- CUP B29J24000850005.
\end{acknowledgments}

\section*{Declaration on Generative AI}
 During the preparation of this work, the author(s) used Claude Opus in order to: Grammar and spelling check. After using these tool(s)/service(s), the author(s) reviewed and edited the content as needed and take(s) full responsibility for the publication’s content. 

\bibliography{sample-ceur}

\end{document}